%% file: AnchorTwin.tex
\documentclass[runningheads]{llncs}
\usepackage[T1]{fontenc}
\usepackage{graphicx}
\usepackage{amsmath}
\usepackage{amssymb}
\usepackage{booktabs}
\usepackage{xcolor}
\usepackage{xspace}
\usepackage[hidelinks]{hyperref}
\usepackage{color}

\graphicspath{{figs/}}

\newif\ifanonymous
\newif\ifshownotes
\shownotestrue          

\newcommand{\method}{AnchorTwin\xspace}

\begin{document}
%
\title{AnchorTwin: Severity-Anchored Shape Atoms for Patient-Specific Counterfactual Anatomy}
\titlerunning{AnchorTwin}
%
\input{authors}
\maketitle              
%
\input{sections/abstract}
\input{sections/introduction}
\input{sections/methods}
\input{sections/experiments}
\input{sections/results}

\input{sections/discussion}
\bibliographystyle{splncs04}
\bibliography{AnchorTwin}

\end{document}

%% file: authors.tex
\ifanonymous
\else
\author{Mokshagna Sai Teja Karanam\inst{1,2} \and
Alan Morris\inst{1} \and
Alzbeta Novotna\inst{4} \and
Loretta Bowman\inst{4} \and
Viraj Govani\inst{4} \and
Jesse A. Goldstein\inst{3,4} \and
Shireen Y. Elhabian\inst{1,2}}
\authorrunning{M. S. Karanam et al.}
\institute{Scientific Computing and Imaging Institute, University of Utah, UT, USA \and
Kahlert School of Computing, University of Utah, UT, USA \and
Department of Plastic Surgery, University of Pittsburgh School of Medicine, PA, USA \and
Division of Pediatric Plastic Surgery, UPMC Children's Hospital of Pittsburgh, PA, USA\\
\email{\{mokshagna.karanam,alan.morris\}@utah.edu}\\
\email{\{novotnaa2,bowmanlr,govanivn\}@upmc.edu}\\
\email{jesse.goldstein@chp.edu, shireen@sci.utah.edu}}
\fi

%% file: sections/abstract.tex
\begin{abstract}
Many conditions alter anatomy while remaining within the broad range of normal variation, and individual cohorts often span multiple conditions. For a given patient, the ideal reference is a counterfactual twin: the same anatomy, build, size, and age, but without the condition. Generating this twin from a single scan is difficult because disease-related deformations overlap with natural anatomical variation, causing existing methods to deform normal anatomy or leave residual pathology. We propose \method, a framework that disentangles patient-specific anatomy from disease-specific shape changes. In coordinates learned from normal subjects, \method represents each shape as the individual's own build plus a sparse, non-negative combination of diagnosis-specific shape atoms anchored to clinicians' severity ratings. A calibrated presence rule leaves normal anatomy unchanged. We evaluate \method on craniosynostosis, in which premature fusion of cranial sutures deforms the skull. On synthetic patients with known twins, \method has the lowest twin error of 16 baselines for metopic and sagittal cases, at 1.70 and 1.91\,mm, and is on par for unicoronal cases, at 1.75\,mm vs.\ 1.72\,mm for the best baseline. It leaves 95\% of normal heads unchanged, and its calibrated intervals cover the true amount of correction in 88--93\% of cases. On real patients, an independent clinical severity pipeline places 91\% of metopic and 99\% of sagittal twins in the normal range. Code will be released upon acceptance.
\keywords{Counterfactual anatomy \and Statistical shape models \and Digital Twins \and Conformal prediction \and Craniosynostosis \and Generative Models}
\end{abstract}


%% file: sections/introduction.tex
\makeatletter
\renewcommand\section{\@startsection{section}{1}{\z@}%
                       {-6\p@ \@plus -2\p@ \@minus -1\p@}%
                       {3\p@ \@plus 1\p@}%
                       {\normalfont\large\bfseries\boldmath
                        \rightskip=\z@ \@plus 8em\pretolerance=10000 }}
\setlength\abovecaptionskip{5\p@}
\renewenvironment{table}
               {\setlength\abovecaptionskip{0\p@}%
                \setlength\belowcaptionskip{4\p@}%
                \@float{table}}
               {\end@float}
\makeatother

\vspace{-2em}

\section{Introduction}
\label{sec:intro}

\vspace{-0.1em}

Counterfactual anatomy aims to estimate what an individual patient's anatomy would look like in the absence of disease, rather than replacing a patient with a population mean or a nearest unaffected neighboring shape. The main objective is to preserve the individual's underlying build (baseline anatomy), size, and age while removing condition-related shape changes~\cite{pawlowski2020,desousaribeiro2023}. We call this unobserved, patient-specific reference the patient's counterfactual twin, or simply the twin.

When natural anatomical variation overlaps with disease-related changes, generating a twin from it becomes a problem of identifiability~\cite{locatello2019}, a patient's build and the associated deformity are interlinked. For example, large displacement along a disease-specific direction may indicate severe deformity in a patient with an average build, but only mild disease in a patient whose natural anatomy already resembles that severe pattern. This is more complex when a cohort is a mix of diagnoses where shape-related changes must be modeled separately~\cite{chartsias2019disentangled}. To address this, we need a framework in which this can be modeled simultaneously, i.e., estimating the twin without changing an individual subject's build, and quantifying uncertainty when the model cannot generate the twin because the scan cannot separate normal variation from pathology.


The proposed method is evaluated in a craniosynostosis cohort, in which the condition is caused by the premature fusion of one or more cranial sutures and occurs in approximately 1 in 2,100–2,500 births~\cite{johnson2011,cornelissen2016}. Growth is restricted across the fused suture and compensated elsewhere, changing the shape of the entire cranial vault. We study the three most common single-suture forms. Sagittal synostosis produces an elongated, narrow head. Metopic synostosis ranges from a mild frontal ridge to severe trigonocephaly, and unicoronal synostosis is a lateralized asymmetry that occurs on either side. For each child, the objective is to estimate the skull without the deformity caused by the fused suture. This reference could help surgeons decide whether to treat mild cases, where the decision is hardest, and support surgical planning, outcome assessment, and communication with families. Existing techniques calculate patient-level scores, such as learned severity scores, angles, and indices, that quantify deviation along one or more population-level directions~\cite{bhalodia2020,beiriger2024}, but they do not generate a reference or separate the deformity from the patient's own anatomy.

Existing approaches such as normative models, age-matched means, and normative variational autoencoders (VAEs)~\cite{marquand2016,marquand2019,bethlehem2022,lawryaguila2022,liu2022} measure how far a scan deviates from normal shapes, but do not address the identifiability problem and cannot build a patient-specific reference, instead replacing the patient's entire anatomy~\cite{mendoza2014,porras2016}. Counterfactual and pseudo-healthy synthesis~\cite{pearl2009,pawlowski2020,rasal2022deep,pmlr-v102-xia19a,sanchez2022healthy,bercea2023} and patient-specific reconstruction~\cite{khanduja2016,hagenah2020,fuessinger2018} focus on restoring anatomy around a focal lesion or missing part, or fit a normal model to an unaffected region~\cite{albrecht2013}, whereas in craniosynostosis the whole skull is deformed by a graded amount. Latent shift~\cite{cohen2021} removes only enough deformity for a classifier to label the scan normal, so part of the deformity can remain. The moment-matching contrastive VAE (MM-cVAE)~\cite{weinberger2022} and the deep structural causal model (Deep SCM)~\cite{pawlowski2020} use latents that are not identifiable without additional assumptions~\cite{aglinskas2022,desousaribeiro2023,locatello2019}, while Gaussian optimal transport (OT)~\cite{delara2024}, least-squares concept erasure (LEACE)~\cite{belrose2023}, and contrastive principal component analysis (PCA)~\cite{abid2018} change the anatomy of normal subjects. Surreal-GAN~\cite{yang2022surreal} and related severity-aware models~\cite{yang2024brain,atad2024} learn disease patterns and how strongly each patient expresses them, but they do not produce a twin. To our knowledge, no existing approach builds a patient-specific twin that uses graded clinical ratings, leaves normal anatomy unchanged at a calibrated rate, and quantifies its own uncertainty.

We propose \method, which builds a patient-specific twin, separating the patient's own build from disease-related shape changes. Our contributions are:

\begin{itemize}
\item A model that represents each scan as the patient's own build plus a sparse combination of diagnosis-specific atoms such that removing the atoms gives a twin by retaining the individual anatomy, while a calibrated presence rule leaves normal scans unchanged.

\item \method learns clinically interpretable atoms anchored to severity trajectories fitted to clinicians' ratings. Two blinded clinicians review the learned atoms and the generated twins, thus supporting the model's interpretability.
\item A family of plausible twins for each patient with calibrated intervals on the amount of correction needed and maps of where the twins vary.
\end{itemize}

We evaluate \method on craniosynostosis, using synthetic patients with known twins and real patient scans. On synthetic patients, \method achieves twin errors of 1.70, 1.91, and 1.75\,mm for metopic, sagittal, and unicoronal cases and leaves 95\% of normal heads unchanged. On real patients, an independent pipeline called CranioRate~\cite{bhalodia2020,beiriger2024,tao2026quantifying} shows 91\% of metopic and 99\% of sagittal twins in the normal range while preserving each child's anatomy.

%% file: sections/methods.tex
\makeatletter
\renewcommand\section{\@startsection{section}{1}{\z@}%
                       {-4\p@ \@plus -1\p@ \@minus -1\p@}%
                       {2\p@ \@plus 1\p@}%
                       {\normalfont\large\bfseries\boldmath
                        \rightskip=\z@ \@plus 8em\pretolerance=10000 }}
\renewcommand\subsection{\@startsection{subsection}{2}{\z@}%
                       {-4\p@ \@plus -1\p@ \@minus -1\p@}%
                       {2\p@ \@plus 1\p@}%
                       {\normalfont\normalsize\bfseries\boldmath
                        \rightskip=\z@ \@plus 8em\pretolerance=10000 }}
\g@addto@macro\normalsize{%
  \setlength\abovedisplayskip{2\p@ \@plus 2\p@ \@minus 2\p@}%
  \setlength\belowdisplayskip{2\p@ \@plus 2\p@ \@minus 2\p@}%
  \setlength\abovedisplayshortskip{0\p@ \@plus 2\p@}%
  \setlength\belowdisplayshortskip{3\p@ \@plus 2\p@ \@minus 1\p@}}
\makeatother
\normalsize

\section{Method}
\label{sec:method}

\renewcommand{\topfraction}{0.9}
\renewcommand{\bottomfraction}{0.8}
\renewcommand{\textfraction}{0.07}
\renewcommand{\floatpagefraction}{0.85}
\setcounter{topnumber}{3}
\setcounter{bottomnumber}{2}
\setcounter{totalnumber}{4}
\setlength{\floatsep}{6pt plus 2pt minus 2pt}
\setlength{\textfloatsep}{6pt plus 2pt minus 2pt}
\setlength{\intextsep}{6pt plus 2pt minus 2pt}
\setlength{\abovecaptionskip}{4pt}
\makeatletter
\setlength{\@fptop}{0pt}
\setlength{\@fpsep}{6pt}
\setlength{\@fpbot}{0pt plus 1fil}
\makeatother

\begin{figure}
\centering
\includegraphics[width=15cm,height=6.9cm,keepaspectratio]{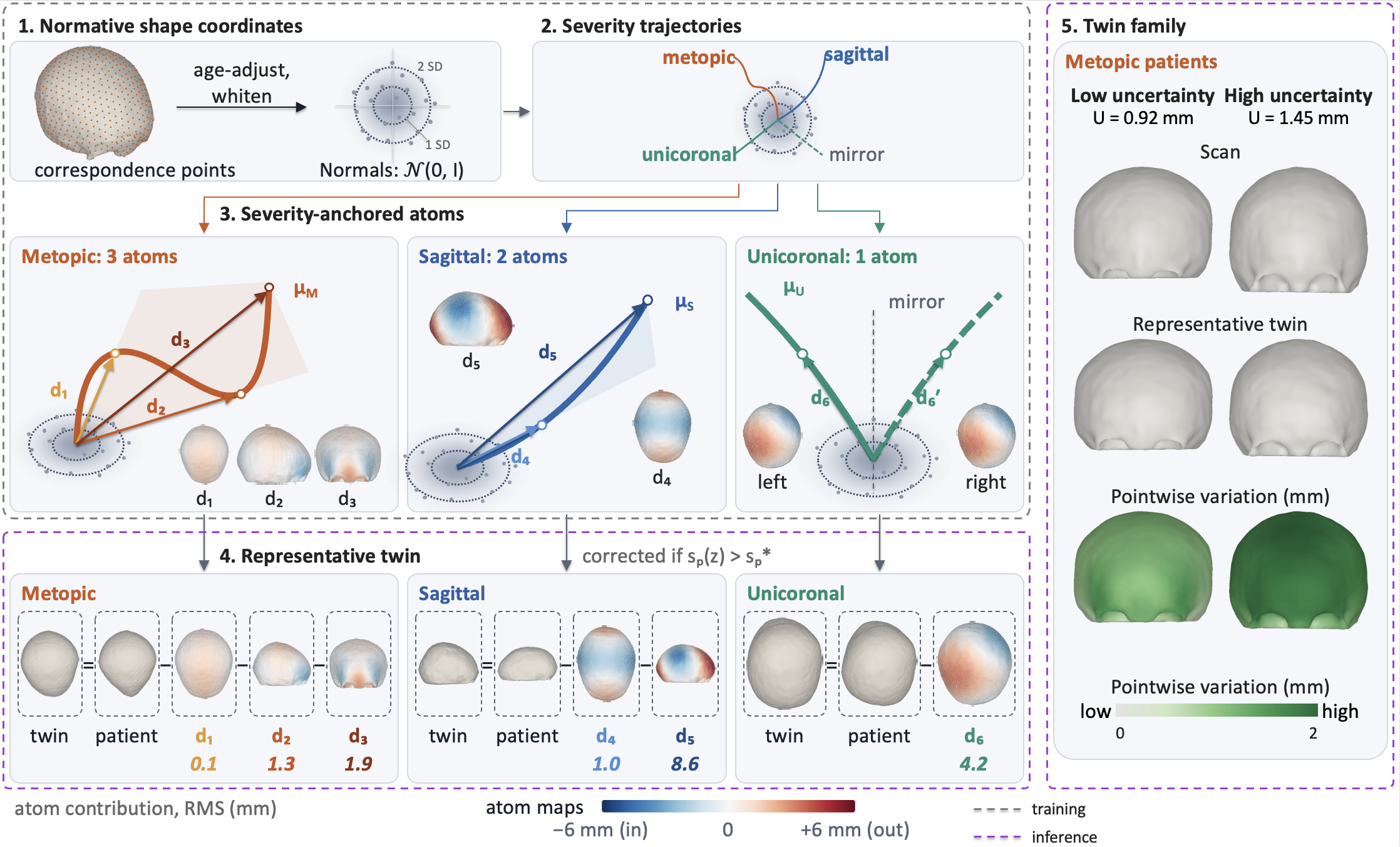}
\vspace{-0.5em}
\caption{\method overview.
\textbf{Training.}
1)\ Age-adjusted skull correspondences are whitened relative to controls.
2)\ For each diagnosis, a trajectory $\boldsymbol{\mu}_M$, $\boldsymbol{\mu}_S$, or $\boldsymbol{\mu}_U$ anchored to expert ratings follows shape changes from the control mean toward more severe cases.
3)\ Diagnosis-specific atoms $\mathbf{d}_1$--$\mathbf{d}_3$ for metopic, $\mathbf{d}_4$--$\mathbf{d}_5$ for sagittal, and $\mathbf{d}_6$ with its mirror $\mathbf{d}_6'$ for unicoronal are learned and aligned at intervals along this trajectory. 
\textbf{Inference.}
4)\ For a new patient, \method infers each atom's activation $h_j$ and subtracts the atoms' contributions from the observed shape to form the representative twin.
5)\ Twin families of two held-out metopic patients with low and high uncertainty $U$: scan, representative twin, and pointwise variation in mm of the sampled twins. $U$ is the RMS spread of the sampled twins in mm. 
}

\label{fig:overview}
\end{figure}

Fig.~\ref{fig:overview} gives an overview of \method, which builds a patient's twin from a 3D skull by separating disease-related changes from the patient's own anatomy. 



\noindent\textbf{Normative shape coordinates.}
\label{sec:shapes}
Each skull is represented by $K$ corresponding surface points $\mathbf{x}\in\mathbb{R}^{3K}$, and \method works with any correspondence method, such as particle-based models~\cite{cates2017} or networks~\cite{adams2026point2ssm++}. The 3D shapes are then aligned by generalized Procrustes analysis without scaling, because head size grows with age, which Eq.~\eqref{eq:age} models, and the twin must keep the patient's size. As unicoronal synostosis can affect either side, the 3D shapes on the left and right sides are pooled using a mirror-symmetric template and a reflection-and-relabeling map $\mathbf{M}\in\mathbb{R}^{3K\times3K}$.

To separate the deformity from normal growth, we subtract the age-dependent control mean and project and rescale the residual into whitened coordinates:
\begin{align}
 \mathbf{y}&=\mathbf{x}-\bar{\mathbf{x}}(a)\in\mathbb{R}^{3K},\qquad
 \bar{\mathbf{x}}(a)=\bar{\mathbf{x}}_0+\bar{\mathbf{x}}_1\log(a/a_{\mathrm{ref}}), \label{eq:age}\\
 \mathbf{z}&=\kappa^{-1/2}\boldsymbol{\Sigma}_B^{-1/2}\mathbf{B}^\top(\mathbf{y}-\mathbf{m})\in\mathbb{R}^p. \label{eq:whiten}
\end{align}
Here $a$ is age, $a_{\mathrm{ref}}$ a reference age, $\bar{\mathbf{x}}_0$ and $\bar{\mathbf{x}}_1$ are the intercept and slope of the regression of control shapes on log-age, $\mathbf{y}$ is the age-adjusted residual, and $\mathbf{m}\in\mathbb{R}^{3K}$ is the control mean of $\mathbf{y}$. The shape directions $\mathbf{B}\in\mathbb{R}^{3K\times p}$   are learned from all training groups weighted equally and augmented with mirrored shapes. The control covariance $\boldsymbol{\Sigma}_B\in\mathbb{R}^{p\times p}$ is estimated via shrinkage, and $\kappa$ is a scale factor calibrated on separate training normals. 
Finally, orthogonal variation outside $\mathbf{B}$, namely $(\mathbf{I}-\mathbf{B}\mathbf{B}^\top)(\mathbf{y}-\mathbf{m})$, is retained in every twin.

\noindent\textbf{Severity-anchored atoms.}
\label{sec:model}
To isolate disease-related deformation from baseline anatomy, we model each whitened shape $\mathbf{z}_i\in\mathbb{R}^p$ as a normal shape $\mathbf{n}_i\in\mathbb{R}^p$ plus a sparse, non-negative combination of deformation atoms:
\begin{equation}
 \mathbf{z}_i=\mathbf{n}_i+\mathbf{D}\mathbf{h}_i,\qquad \mathbf{n}_i\sim\mathcal{N}(\mathbf{0},\mathbf{I}_p),\quad
 h_{ij}\geq0,\quad\|\mathbf{d}_j\|=1,
 \label{eq:model}
\end{equation}
where $\mathbf{D}=[\mathbf{d}_1,\ldots,\mathbf{d}_J]\in\mathbb{R}^{p\times J}$ is the dictionary of unit-norm atoms and $\mathbf{h}_i\in\mathbb{R}^J_{\geq0}$ collects the activations, with $h_{ij}$ the activation of atom $j$ for subject $i$.
Subtracting the estimated contribution $\mathbf{D}\hat{\mathbf{h}}_i$ gives the subject's twin.

\noindent\textbf{Severity trajectories.} To anchor atoms to clinical severity, we first model how each diagnosis progresses morphologically. For diagnosis $P$ with training patients $\mathcal{T}_P$, we extract the principal directions along which patient shapes deviate from the normal unit-covariance, given by the $w$ leading eigenvectors held in $\mathbf{V}_P\in\mathbb{R}^{p\times w}$.
Within this subspace, projected shapes $\boldsymbol{\xi}_i=\mathbf{V}_P^\top \mathbf{z}_i\in\mathbb{R}^{w}$ are modeled along a smooth trajectory indexed by latent severity $\ell_i\sim\mathcal{U}(0,1)$, which simultaneously governs clinician ratings $Y_{ir}$ via a partial-credit model:
\begin{equation}
\begin{aligned}
 \boldsymbol{\xi}_i\mid\ell_i&\sim\mathcal{N}\big(\boldsymbol{\mu}_P(\ell_i),\sigma_P^2\mathbf{I}_{w}\big),\\
 \Pr(Y_{ir}=c\mid\ell_i)&\propto
 \exp\!\left(c\theta_P\ell_i-\sum_{c'=1}^{c}\beta_{g(r)c'}\right),
 \quad\theta_P>0.
\end{aligned}
\label{eq:legs}
\end{equation}
Here $\boldsymbol{\mu}_P(\ell)=\boldsymbol{\Gamma}_P^\top[\boldsymbol{\phi}(\ell)-\boldsymbol{\phi}(0)]\in\mathbb{R}^{w}$ parameterizes the trajectory from the normals origin using a cubic spline basis $\boldsymbol{\phi}(\ell)\in\mathbb{R}^q$ and coefficients $\boldsymbol{\Gamma}_P\in\mathbb{R}^{q\times w}$, and $\sigma_P^2$ is the residual variance around the trajectory. In the rating model, $\theta_P$ controls rating sensitivity to severity, while for rater $r$ in rater group $g(r)$ the thresholds $\beta_{g(r)c'}$ account for differences in how raters apply severity categories from mild to very severe. Joint estimation via regularized expectation-maximization allows unrated scans to inform the trajectory's geometry while rated scans calibrate severity levels along it. Because these trajectories are curved, multiple atoms are required to capture local deformation patterns across severity stages, and expert clinical ratings assign each atom to its severity level.

\noindent\textbf{Dictionary learning.} Atoms and activations are optimized jointly to reconstruct patient shapes while anchoring atoms to the severity trajectories. For subject $i$, the active set $\mathcal{A}(i)$ includes diagnosis-specific and shared atoms, as well as out-of-diagnosis atoms, which receive a higher sparsity penalty $\lambda_{ij}$. The objective combines reconstruction error, sparsity, trajectory alignment via optimal transport (OT), and spreading each diagnosis's atoms across severity levels:
\begin{equation}
 \sum_i\Big[\|\mathbf{z}_i-\mathbf{D}\mathbf{h}_i\|^2+\sum_{j\in\mathcal{A}(i)}\lambda_{ij}h_{ij}\Big]
 +\gamma_{\mathrm{OT}}\mathrm{OT}(\mathbf{D},\boldsymbol{\mu})+\gamma_{\mathrm{sp}}\sum_P\mathrm{Spread}(\mathbf{D}_P,\boldsymbol{\mu}_P),
\label{eq:atoms}
\vspace{-0.5em}
\end{equation}
subject to the constraints in Eq.~\eqref{eq:model}, where $\mathbf{D}_P$ denotes the atoms for diagnosis $P$, $\boldsymbol{\mu}=\{\boldsymbol{\mu}_P\}_P$, and $\gamma_{\mathrm{OT}}$ and $\gamma_{\mathrm{sp}}$ are weights.

The alignment term $\mathrm{OT}(\mathbf{D},\boldsymbol{\mu})$ uses unbalanced optimal transport~\cite{cuturi2013,chizat2018} to softly match atoms to diagnosis trajectories using directional transport costs:
\begin{equation}
 C_{jP}=1-\max_{\ell\in\mathcal{G}_+}\cos(\mathbf{V}_P^\top\mathbf{d}_j,\boldsymbol{\mu}_P(\ell)),
 \label{eq:transport-cost}
\end{equation}
where $\mathcal{G}_+$ is the discrete severity grid for $\ell\geq0.05$ and $\cos(\cdot,\cdot)$ denotes cosine similarity. Unbalanced transport fixes each atom's marginal mass while allowing trajectory marginals to vary, accommodating differing numbers of atoms per diagnosis; poorly matching atoms are absorbed by a dustbin node rather than forced onto a trajectory, and mirror copies are excluded.

To prevent atoms from collapsing onto a single severity level, the spread penalty $\sum_{j\in P}\omega_j(\tilde\ell_j-t_j)^2$ regularizes each atom's expected severity $\tilde\ell_j$ computed as a softmax-weighted average over $\mathcal{G}_+$ based on directional alignment toward its cumulative midpoint $t_j$, weighted by normalized transport mass $\omega_j$. We optimize Eq.~\eqref{eq:atoms} via alternating minimization over activations and atoms, projecting shared atoms orthogonal to the severity trajectories and their mirrors. 


\noindent\textbf{Posterior inference and presence.}
\label{sec:posterior}
Patients typically express only a subset of diagnosis atoms and normals express none, we place a spike-and-slab prior~\cite{mitchell1988,ishwaran2005} on each activation:
$p(h_j)=\pi_j\delta_0(h_j)+(1-\pi_j)\operatorname{Exp}(h_j;\vartheta_j)$,
where $\pi_j$ is the null probability at point mass $\delta_0$ and $\vartheta_j$ is the exponential rate parameter. Combining this prior with Eq.~\eqref{eq:model} yields posterior
\vspace{-0.3em}
\begin{equation}
 p(\mathbf{h}\mid\mathbf{z})\propto\mathcal{N}(\mathbf{z};\mathbf{D}\mathbf{h},\mathbf{I}_p)
                  \prod_{j\in\mathcal{A}}p(h_j).
 \label{eq:posterior}
\end{equation}

\vspace{-0.3em}

Since Eq.~\eqref{eq:posterior} has no closed form, we sample it by coordinate-wise Gibbs updates, drawing each atom's inclusion indicator and then, when active, its positive activation from a truncated normal. Prior hyperparameters $(\pi_j,\vartheta_j)$ are estimated by Monte Carlo EM with cross-fitting inferring each patient's activations under a dictionary trained without that subject to prevent overfitting.

Normal heads can vary in ways that partly resemble the learned atoms, so even a normal head gets small nonzero atom activations. We therefore correct a scan only when there is clear evidence of the diagnosis. The diagnosis score $s_P(\mathbf{z})=\sum_{j\in P}\mathbb{E}[h_j\mid\mathbf{z}]$ sums the scan's estimated activations of that diagnosis's atoms, and we correct only above a threshold $s_P^\star$. The threshold is set from $N$ calibration normals so that a fraction $1-\alpha$ of normals stay unchanged and mild patients still get corrected. We set the hyperparameter $\alpha=0.05$, the conventional 5\% error level, so that 95\% of normal heads are left unchanged. Their scores are sorted, and $s_P^\star$ is the $\lceil(1-\alpha)(N+1)\rceil$-th smallest. 
The target fraction is approximate because $\kappa$ is fitted on the same normals. 

\noindent\textbf{Twins and uncertainty.}
\label{sec:twins}
If the presence rule is not met, the scan is unchanged. Otherwise, posterior draws define a twin family, and the posterior mean gives the representative twin:
\begin{equation}
 \tilde{\mathbf{z}}=\mathbf{z}-\mathbf{D}\mathbf{h}^{(b)},\quad \mathbf{h}^{(b)}\sim p(\mathbf{h}\mid\mathbf{z}),\qquad
 \hat{\mathbf{z}}=\mathbf{z}-\mathbf{D}\,\mathbb{E}[\mathbf{h}\mid\mathbf{z}].
 \label{eq:twins}
\end{equation}
In physical space, $\hat{\mathbf{x}}=\mathbf{x}-\sum_j\mathbb{E}[h_j\mid\mathbf{z}]\boldsymbol{\Delta}_j$ and $\tilde{\mathbf{x}}=\mathbf{x}-\sum_jh_j^{(b)}\boldsymbol{\Delta}_j$, where $\boldsymbol{\Delta}_j=\kappa^{1/2}\mathbf{B}\boldsymbol{\Sigma}_B^{1/2}\mathbf{d}_j\in\mathbb{R}^{3K}$. The supplied diagnosis determines which presence gate is tested. When it opens, the representative twin removes the posterior-mean contributions of all atoms that are present.

For a fixed dictionary and exact posterior before gating, let $\boldsymbol{\Psi}=\mathbb{E}[\operatorname{Cov}(\mathbf{D}\mathbf{h}\mid\mathbf{z})]\in\mathbb{R}^{p\times p}$ be the average posterior covariance of the removed deformation.
\vspace{-0.3em}
\begin{proposition}[Representative twin]\label{prop:point}
$\hat{\mathbf{z}}=\mathbb{E}[\mathbf{n}\mid\mathbf{z}]$, $\mathbb{E}[\hat{\mathbf{z}}]=\mathbf{0}$,
$\operatorname{Cov}(\hat{\mathbf{z}})=\mathbf{I}_p-\boldsymbol{\Psi}$, and
$\mathbb{E}[\|\hat{\mathbf{z}}-\mathbf{n}\|^2]=\operatorname{tr}(\boldsymbol{\Psi})$.
\end{proposition}
{
\begin{proof}
From Eq.~\eqref{eq:model}, $\mathbf{n}=\mathbf{z}-\mathbf{D}\mathbf{h}$, so
\[
\mathbb{E}[\mathbf{n}\mid\mathbf{z}]=\hat{\mathbf{z}},\qquad
\operatorname{Cov}(\mathbf{n}\mid\mathbf{z})=\operatorname{Cov}(\mathbf{D}\mathbf{h}\mid\mathbf{z}).
\]
Since $\mathbf{n}\sim\mathcal{N}(\mathbf{0},\mathbf{I}_p)$, the laws of total expectation and total variance give
\[
\mathbb{E}[\hat{\mathbf{z}}]=\mathbb{E}[\mathbf{n}]=\mathbf{0},\qquad
\operatorname{Cov}(\hat{\mathbf{z}})=\operatorname{Cov}(\mathbf{n})-\mathbb{E}[\operatorname{Cov}(\mathbf{n}\mid\mathbf{z})]=\mathbf{I}_p-\boldsymbol{\Psi},\]
\[
\mathbb{E}[\|\hat{\mathbf{z}}-\mathbf{n}\|^2]=\mathbb{E}[\operatorname{tr}\operatorname{Cov}(\mathbf{n}\mid\mathbf{z})]=\operatorname{tr}(\boldsymbol{\Psi}).
\]
\end{proof}}
\begin{proposition}[Twin family]\label{prop:family}
Conditioned on $\mathbf{z}$, $\tilde{\mathbf{z}}$ and $\mathbf{n}$ are independent draws from $p(\mathbf{n}\mid\mathbf{z})$. Thus $\tilde{\mathbf{z}}\sim\mathcal{N}(\mathbf{0},\mathbf{I}_p)$ and
$\mathbb{E}[\|\tilde{\mathbf{z}}-\mathbf{n}\|^2]=2\operatorname{tr}(\boldsymbol{\Psi})$.
\end{proposition}
{
\begin{proof}
The draw $\mathbf{h}^{(b)}\sim p(\mathbf{h}\mid\mathbf{z})$ is independent of the true $\mathbf{h}$ given $\mathbf{z}$, so $\tilde{\mathbf{z}}$ and $\mathbf{n}$ are independent with the same distribution given $\mathbf{z}$. Hence $\tilde{\mathbf{z}}$ has the marginal $\mathcal{N}(\mathbf{0},\mathbf{I}_p)$ of $\mathbf{n}$, and
\[
\mathbb{E}[\|\tilde{\mathbf{z}}-\mathbf{n}\|^2]
=\mathbb{E}\big[\mathbb{E}[\|\tilde{\mathbf{z}}-\mathbf{n}\|^2\mid\mathbf{z}]\big]
=\mathbb{E}[2\operatorname{tr}\operatorname{Cov}(\mathbf{n}\mid\mathbf{z})]
=2\operatorname{tr}(\boldsymbol{\Psi}).
\]
\end{proof}}
\vspace{-0.5em}
To include uncertainty $U$ in the learned atoms, we bootstrap by refitting dictionaries on resampled training patients and combine them with different posterior draws. Each member $\tilde{\mathbf{x}}$ of the resulting twin family has root-mean-square displacement $\|\mathbf{x}-\tilde{\mathbf{x}}\|/\sqrt K$. The uncertainty $U$ (mm) is the RMS spread of the twin family, $U=\big(\mathbb{E}\|\tilde{\mathbf{x}}-\mathbb{E}\tilde{\mathbf{x}}\|^2/K\big)^{1/2}$, and pointwise variation is the spread per point.


%% file: sections/experiments.tex
\section{Experiments}
\label{sec:experiments}
\noindent\textbf{Data.} \method is evaluated on a retrospective dataset of 1,996 de-identified CT-derived skull surfaces, extracted with the CranioRate toolset~\cite{bhalodia2020,beiriger2024}, which is available online to clinicians. Out of these, 197 are normal, and 730 are metopic, 700 sagittal, 141 left unicoronal, and 228 right unicoronal single-suture craniosynostosis scans. Median ages at imaging were 9.4 months for controls, 5.3 months for metopic, 4.0 months for sagittal, 4.5 months for left unicoronal, and 4.6 months for right unicoronal. Expert severity ratings on a 0--4 scale of 38 normal, 30 metopic, 29 sagittal, 24 left unicoronal, and 16 right unicoronal scans were used to fit the severity trajectories. We reserved 58 postoperative metopic scans from patients aged 15.4 months and 263 postoperative sagittal scans from patients aged 38.3 months for comparisons of generated twins and surgical outcomes. Each skull is represented by $K=1{,}024$ corresponding surface points obtained with Point2SSM++~\cite{adams2026point2ssm++}, a lightweight network that works directly on point clouds. The study, including the blinded clinician review, was approved by the authors' institutional review board.


\noindent\textbf{Evaluation protocol.} All 1,996 real patient scans are split into five stratified cross validation folds by diagnosis, and if a child has more than one scan all of their scans go into the same fold. Within each outer training fold, the normals are split into two sets. One set builds the normal shape coordinates of Sec.~\ref{sec:method}, and the other calibrates the scale factor $\kappa$ and the presence thresholds $s_P^\star$, which decide when a scan counts as clearly affected. The uncertainty intervals are calibrated on synthetic patients built from training scans. Each held-out normal is tested against the presence rule of every diagnosis, whereas the training patients inform severity trajectories, atoms, and activation priors. Correspondence networks and model parameters are trained within the outer training fold, while inner folds are used for hyperparameter tuning, such as the number of atoms per diagnosis. Representative twins ($\hat{\mathbf{x}}$) are used for clinical-score evaluations and the twin family ($\tilde{\mathbf{x}}$) for uncertainty. \method is tested on real and synthetic patients. We created 2,917 synthetic patients, 1,152 metopic, 1,152 sagittal, and 613 unicoronal, split into folds like the real patients. A synthetic patient is created by adding the mean displacement from $k$ held-out patients with the same diagnosis to a randomly selected held-out normal of the same age. The displacement is the patient's mean age-adjusted residual deformity minus the mean normal. The normal scan used to create a synthetic patient is its ground-truth twin. 


\noindent\textbf{Baselines.} \method  is compared against 16 baselines using the same correspondence points, age-adjusted residuals, and cross-validation splits. Of the 16 baselines, 11 are classical or linear. Two replace the input with a normal reference, the age-matched mean and the nearest normal scan by Mahalanobis distance~\cite{mendoza2014,porras2016}. Three constrain the twin using a shape model through normal-subspace projection, Gaussian maximum a posteriori (MAP) shrinkage~\cite{albrecht2013}, and a normal with each coordinate clamped within $\pm 3$ standard deviations~\cite{mendoza2014}. The remaining six estimate correction using a rank-one axis from the normal mean to the patient mean, two one-pattern variants with a calibrated gate and both differ in least-squares and posterior estimates of the correction amount, contrastive PCA~\cite{abid2018}, linear concept erasure~\cite{belrose2023}, projection to the nearest point within the normal region under a metric learned from patient and normal labels~\cite{alishahi2024}. The five deep and transport baselines are Gaussian OT~\cite{delara2024}, Normative VAE trained only on normals~\cite{lawryaguila2022}, MM-cVAE~\cite{weinberger2022}, whose patient-specific latents are set to zero~\cite{weinberger2022}, Latent-shift baseline that edits the shape until a classifier predicts the twin~\cite{cohen2021}, and Deep SCM, which sets the diagnosis to normal~\cite{pawlowski2020}.


\noindent\textbf{Clinical evaluation.} To evaluate clinical validity, reconstructed meshes are scored by the independent CranioRate pipeline~\cite{bhalodia2020,beiriger2024,tao2026quantifying}, which provides a metopic severity score (MSS) and a sagittal severity score (SSS) learned from expert ratings. These scores are  approximately 0 to 10, with higher scores indicating more severe morphology. CranioRate also computes the Cranial Morphology Deviation (CMD) score~\cite{beiriger2024}, which quantifies how far a skull deviates from normals. Higher CMD indicates greater deviation from normal shapes. We evaluate unicoronal synostosis using CMD because no unicoronal severity score exists. The normal range of each score comes from the 197 normal scans, 2.5--97.5\% for MSS and SSS and at or below the 95th percentile for CMD. CranioRate is independent of \method. It uses its own processing and normal reference, but its severity scores were learned from expert ratings of the same clinical population we used.

%% file: sections/results.tex
\section{Results}
\label{sec:results}

\renewcommand{\topfraction}{0.9}
\renewcommand{\bottomfraction}{0.8}
\renewcommand{\textfraction}{0.07}
\renewcommand{\floatpagefraction}{0.85}
\setcounter{topnumber}{3}
\setcounter{bottomnumber}{2}
\setcounter{totalnumber}{4}
\setlength{\floatsep}{6pt plus 2pt minus 2pt}
\setlength{\textfloatsep}{6pt plus 2pt minus 2pt}
\setlength{\intextsep}{6pt plus 2pt minus 2pt}
\setlength{\abovecaptionskip}{4pt}
\makeatletter
\setlength{\@fptop}{0pt}
\setlength{\@fpsep}{6pt}
\setlength{\@fpbot}{0pt plus 1fil}
\makeatother

\begin{figure}
\centering
\includegraphics[width=12.2cm,height=4.5cm,keepaspectratio]{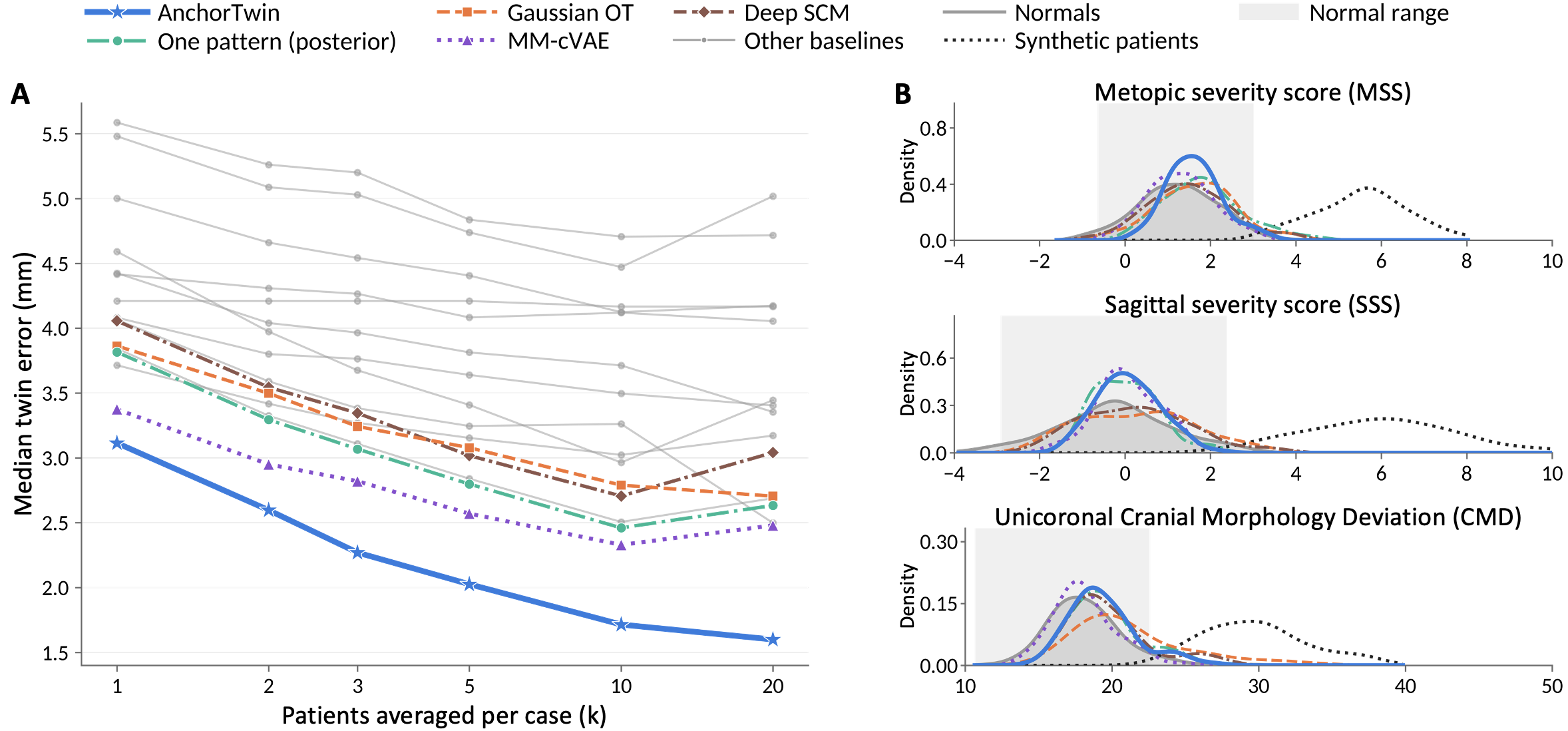}

\vspace{-0.8em}

\caption{Synthetic validation. A) Median twin error (mm) across patient counts $k$ on a log scale - Gaussian OT~\cite{delara2024}, MM-cVAE~\cite{weinberger2022}, Deep SCM~\cite{pawlowski2020} and other baselines in grey. 
B) CranioRate~\cite{bhalodia2020,beiriger2024,tao2026quantifying} score densities of normals, patients, and twins of \method, One pattern (posterior), Gaussian OT, MM-cVAE, and Deep SCM. shading: normal range.}
\label{fig:k}
\end{figure}

\noindent\textbf{Deformity removal and preservation of normal scans.}
\label{sec:res-synth}Across the synthetic cohort in Table~\ref{tab:synth}, \method has the lowest median twin error for metopic and sagittal cases, 31\% and 29\% below the strongest baseline, MM-cVAE~\cite{weinberger2022}. For unicoronal cases, it is comparable to the one-pattern baselines and 11\% below the best deep generative baseline. CranioRate~\cite{bhalodia2020,beiriger2024,tao2026quantifying} scores move the twins of \method, like those of the strongest baselines, toward the normal range in Fig.~\ref{fig:k}B. Thus \method has the best balance of recovering the twin and leaving unaffected anatomy unchanged. Population and deep generative baselines alter every normal scan, whereas conservative methods change fewer normal scans but leave deformity.

\begin{figure}
\centering
\includegraphics[width=12.2cm,height=4.2cm,keepaspectratio]{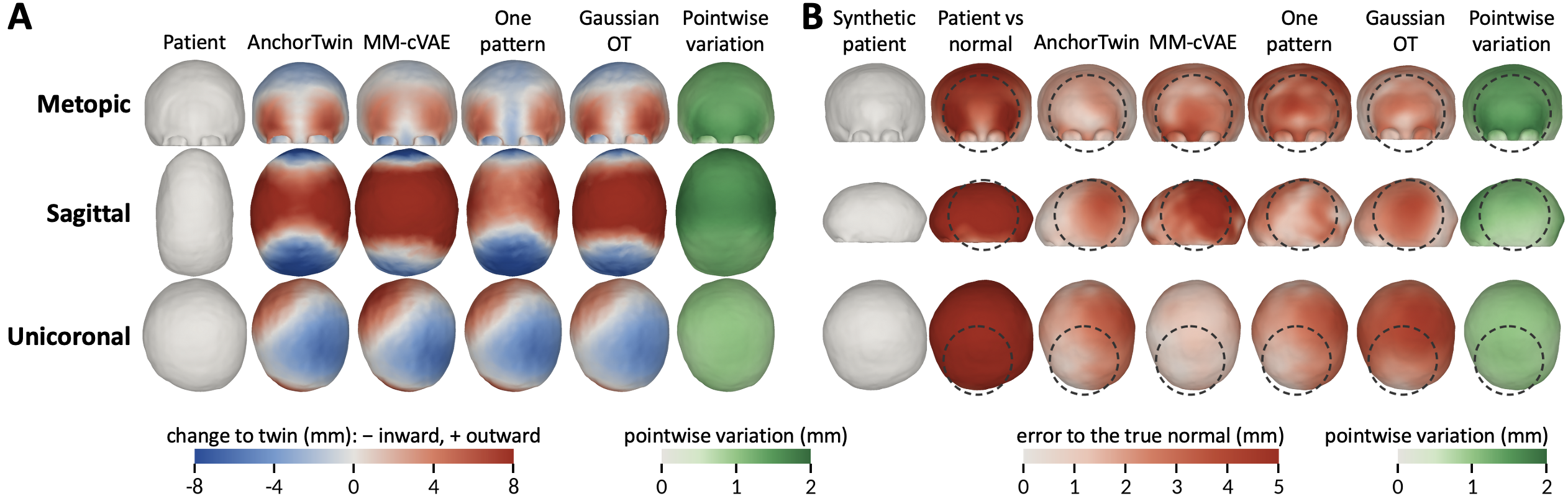}

\vspace{-0.8em}

\caption{Qualitative comparisons. (A) Real patients: displacement from the patient to its twin. (B) Synthetic patients: the patient, then point-wise distance to its known ground truth for the patient and each model generated twin. Baselines: MM-cVAE~\cite{weinberger2022}, one pattern (posterior), and Gaussian OT~\cite{delara2024}, the strongest deep generative, linear, and transport baselines in Table~\ref{tab:synth}. Last column: pointwise variation (mm) of the \method twin family (darker = more variation).}
\label{fig:qual}
\end{figure}

For each diagnosis, we divided held-out patients into mild, moderate, and severe groups based on their estimated severity. All $k$ patients used to generate a synthetic patient came from the same diagnosis and severity group, so increasing $k$ averages deformities within a severity group. As shown in Fig.~\ref{fig:k}A, \method had the lowest median twin error at every evaluated $k$. Its error was 8\% lower than that of MM-cVAE~\cite{weinberger2022} at $k=1$ and 35\% lower at $k=20$. The deformities added to synthetic patients come from real patients and are not projected onto the atoms. About a third of the added displacement lies outside the atom span, 35\% for moderate and 31\% for severe cases, yet \method still had the lowest error at $k=1$. Fig.~\ref{fig:qual}B shows that \method reduces point-wise error within the target deformity and changes the rest of the skull less than the baselines. 



\begin{table}
\vspace{3pt}
\centering
\caption{Twin error is the RMSE between the generated and the known twin of each synthetic patient. Change in normals is RMS displacement of real held-out unaffected scans. Both are reported as median [IQR] across scans. Unchanged normals is the percentage of real unaffected scans returned unchanged, reported as mean $\pm$ SD across folds. Bold: lowest twin error per diagnosis and most unchanged normals among correction methods.}
\label{tab:synth}
\vspace{-6pt}
\scriptsize
\setlength{\tabcolsep}{1.6pt}
\renewcommand{\arraystretch}{1.0}
\resizebox{\textwidth}{!}{%
\begin{tabular}{c|c||c|c|c||c|c}
 & & \multicolumn{3}{c||}{\textbf{Twin error (mm)} $\downarrow$} & \textbf{Change in} & \textbf{Unchanged} \\
 & \textbf{Methods} & \textbf{Metopic} & \textbf{Sagittal} & \textbf{Unicoronal} & \textbf{normals (mm)} $\downarrow$ & \textbf{normals (\%)} $\uparrow$ \\
\hline
 & Scan (no correction) & 2.84$\,$[1.36] & 6.36$\,$[1.27] & 4.50$\,$[1.15] & 0.00 & 100 \\
\hline
 & Age-matched mean~\cite{mendoza2014,porras2016} & 4.17$\,$[1.49] & 4.17$\,$[1.49] & 4.21$\,$[1.55] & 4.17$\,$[1.49] & 0 \\
 & Closest normal~\cite{mendoza2014,porras2016} & 3.50$\,$[1.85] & 4.69$\,$[1.92] & 4.13$\,$[2.46] & 2.89$\,$[1.55] & 0 \\
\smash{\rotatebox[origin=c]{90}{\textbf{Normal}}} & Normal subspace & 2.70$\,$[1.44] & 6.25$\,$[1.24] & 4.41$\,$[1.07] & 1.09$\,$[0.26] & 0 \\
 & Gaussian MAP~\cite{albrecht2013} & 2.70$\,$[1.44] & 6.25$\,$[1.24] & 4.40$\,$[1.07] & 1.09$\,$[0.26] & 0 \\
 & Tailored normal~\cite{mendoza2014} & 2.84$\,$[1.37] & 4.09$\,$[1.54] & 4.06$\,$[0.97] & 0.81$\,$[0.17] & 0 \\
\hline
 & Rank-one axis & 2.51$\,$[1.18] & 2.85$\,$[1.07] & 4.27$\,$[1.02] & 0.00$\,$[0.00] & 91$\,\pm\,$3 \\
 & One pattern (least squares) & 2.92$\,$[1.01] & 2.78$\,$[1.09] & 1.73$\,$[0.74] & 0.00$\,$[0.00] & 94$\,\pm\,$4 \\
\smash{\raisebox{-0.5\normalbaselineskip}{\rotatebox[origin=c]{90}{\textbf{Linear}}}} & One pattern (posterior) & 2.85$\,$[1.03] & 2.76$\,$[1.07] & \textbf{1.72$\,$[0.76]} & 0.00$\,$[0.00] & 94$\,\pm\,$4 \\
 & Contrastive PCA~\cite{abid2018} & 3.36$\,$[1.47] & 3.09$\,$[1.54] & 2.44$\,$[1.66] & 2.32$\,$[1.74] & 0 \\
 & LEACE~\cite{belrose2023} & 2.51$\,$[1.32] & 4.65$\,$[1.79] & 2.71$\,$[0.92] & 1.87$\,$[1.17] & 0 \\
 & Learned metric~\cite{alishahi2024} & 2.91$\,$[1.33] & 5.15$\,$[1.18] & 4.08$\,$[1.10] & 0.00$\,$[0.00] & 79$\,\pm\,$3 \\
\hline
 & Gaussian OT~\cite{delara2024} & 2.73$\,$[1.11] & 2.89$\,$[1.12] & 3.09$\,$[1.85] & 3.42$\,$[1.70] & 0 \\
 & Normative VAE~\cite{lawryaguila2022} & 2.58$\,$[1.31] & 4.26$\,$[1.39] & 3.53$\,$[1.43] & 1.65$\,$[0.86] & 0 \\
\smash{\rotatebox[origin=c]{90}{\textbf{Deep}}} & MM-cVAE~\cite{weinberger2022} & 2.49$\,$[1.15] & 2.68$\,$[1.25] & 1.96$\,$[0.90] & 1.03$\,$[0.57] & 0 \\
 & Latent shift~\cite{cohen2021} & 3.91$\,$[2.30] & 5.36$\,$[1.79] & 4.61$\,$[2.07] & 0.00$\,$[0.00] & 90$\,\pm\,$2 \\
 & Deep SCM~\cite{pawlowski2020} & 3.35$\,$[1.01] & 2.96$\,$[1.28] & 2.06$\,$[0.77] & 3.07$\,$[1.08] & 0 \\
\hline
 & \method & \textbf{1.70$\,$[0.95]} & \textbf{1.91$\,$[0.98]} & 1.75$\,$[0.76] & 0.00$\,$[0.00] & \textbf{95$\,\pm\,$4} \\
\end{tabular}}
\vspace{-3pt}
\end{table}


\noindent\textbf{Anatomy Preservation.}
To assess how well each method preserves individual anatomy that needs little correction, we measured reconstruction error at points displaced by less than 1\,mm by the added synthetic deformity. Table~\ref{tab:unique} shows that \method achieved errors close to those of the uncorrected scans and lower than Deep SCM~\cite{pawlowski2020}, Gaussian OT~\cite{delara2024}, and MM-cVAE~\cite{weinberger2022}. 

\begin{figure}
\centering
\includegraphics[width=12.2cm,height=5.7cm,keepaspectratio]{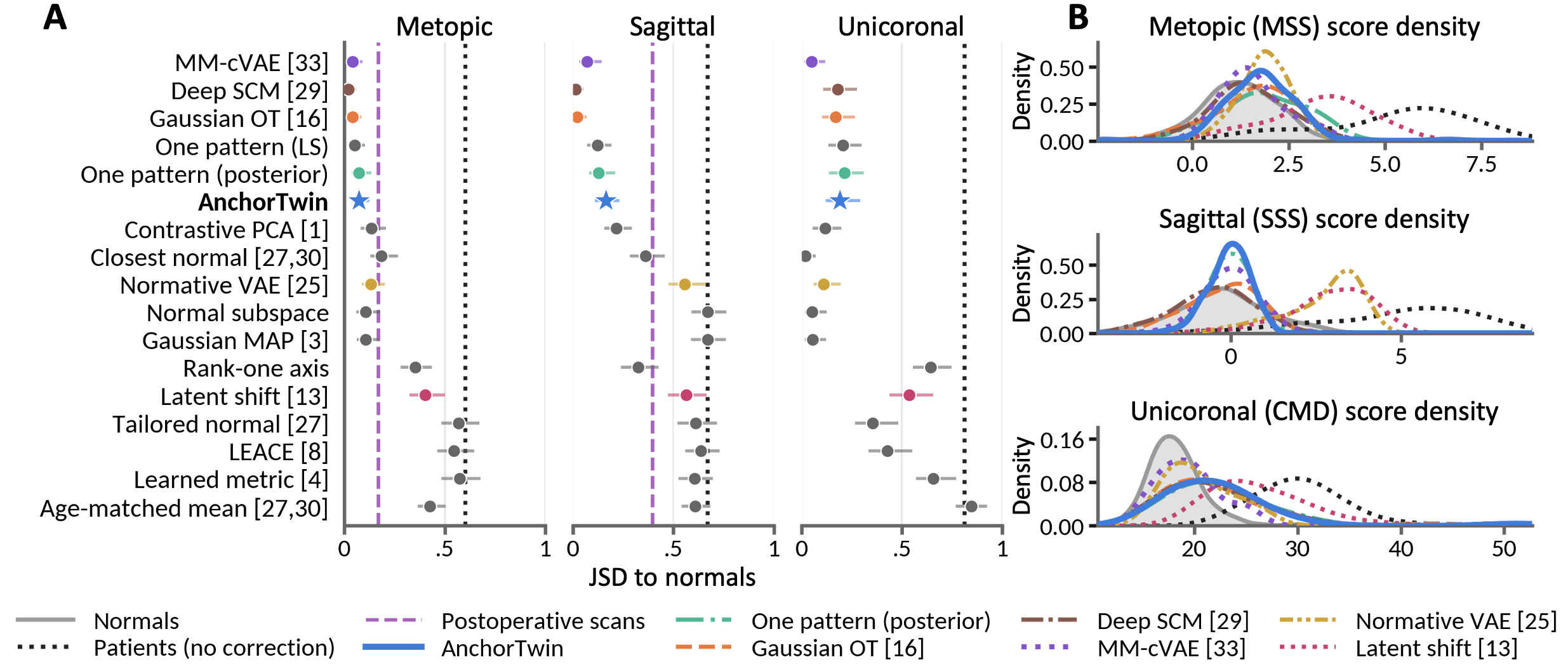}

\vspace{-0.8em}

\caption{Real patients. (A) JSD between each method's twins and normals per CranioRate~\cite{bhalodia2020,beiriger2024,tao2026quantifying} score (MSS, SSS, CMD). lines: uncorrected and post-op scans. (B) Score densities of normals, patients, and twins of \method, one pattern (posterior), and deep baselines~\cite{delara2024,pawlowski2020,weinberger2022,lawryaguila2022,cohen2021}.}
\label{fig:jsd}
\end{figure}

Real scans have no known twin, so the twin error cannot be computed. We therefore measured how much each method changed the part of the skull least affected by the deformity. We defined this region as half of the points where the mean affected skull differs least from the mean normal skull. A smaller change there means more of the child's own skull shape is kept. For each method we computed the RMS change between the input scan and its twin over these points shown in Table~\ref{tab:unique}. Compared with the deep baselines Gaussian OT~\cite{delara2024}, MM-cVAE~\cite{weinberger2022}, and Deep SCM~\cite{pawlowski2020}, \method changed this region 8\% less than the best of them for metopic cases, and about as much, 1--2\% less, for sagittal and unicoronal cases. Normative VAE~\cite{lawryaguila2022} and latent shift~\cite{cohen2021} made smaller changes in the least-affected sagittal region, but their twins' score distributions remained farther from the normal reference with higher Jensen-Shannon divergence in Fig.~\ref{fig:jsd}A. On unicoronal cases, \method and Normative VAE were similar.

\begin{figure}[t]
\centering
\includegraphics[width=12cm,height=4.5cm,keepaspectratio]{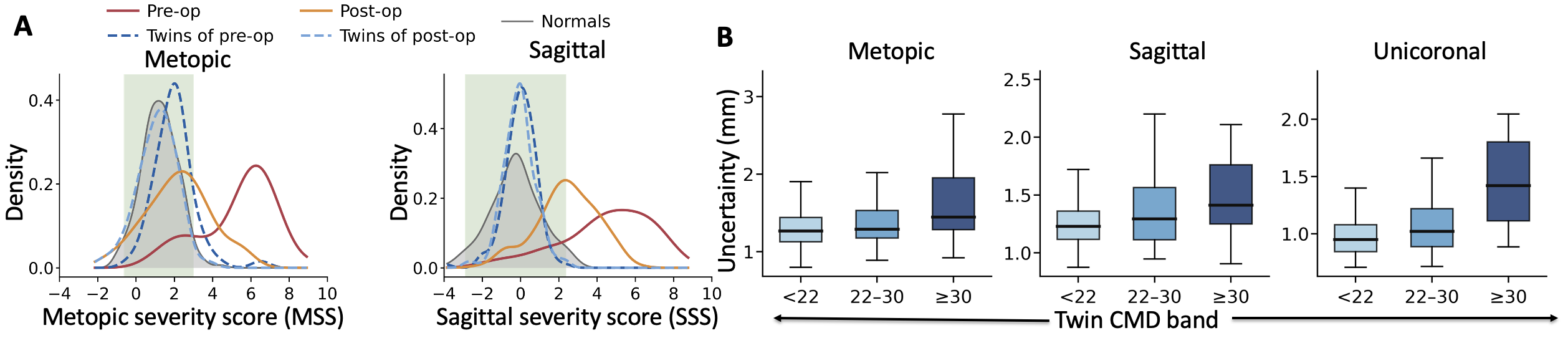}


\caption{(A)~CranioRate~\cite{bhalodia2020,beiriger2024,tao2026quantifying} severity scores of preoperative and postoperative scans and their twins in metopic and sagittal cases, shading represents normal range. (B)~ Uncertainty $U$ (mm) for twins grouped by their remaining CMD. The cutoff at 22 is about the upper limit of the normal CMD range and 30 is above the CMD of every normal scan. Darker boxes: more abnormal twins.}
\vspace{-0.5em}
\label{fig:postop}
\end{figure}

\begin{table}

\vspace{3pt}
\centering
\caption{Preservation of individual anatomy. Synthetic patients: RMS error to the known twin at points displaced by less than 1\,mm by the added deformity and the scan row gives error before correction. Real patients with no known twin: RMS change from the input scan in the half of the points where affected and unaffected mean skulls differ least. Bold: lowest among correction methods. Values: mm, median [IQR].}
\label{tab:unique}
\vspace{-6pt}
\scriptsize
\setlength{\tabcolsep}{9pt}
\renewcommand{\arraystretch}{1.0}
\begin{tabular}{c|c||c|c|c}
 & \textbf{Methods} & \textbf{Metopic} & \textbf{Sagittal} & \textbf{Unicoronal} \\
\hline
 & Scan (no correction) & 0.68 [0.07] & 0.80 [0.04] & 0.71 [0.06] \\
 & Gaussian OT~\cite{delara2024} & 1.75 [0.83] & 1.16 [0.59] & 0.99 [0.69] \\
 & Normative VAE~\cite{lawryaguila2022} & 1.50 [0.82] & 1.11 [0.37] & 1.19 [0.48] \\
\smash{\rotatebox[origin=c]{90}{\textbf{Synthetic}}} & MM-cVAE~\cite{weinberger2022} & 1.51 [0.97] & 0.84 [0.46] & 0.91 [0.47] \\
 & Latent shift~\cite{cohen2021} & 1.73 [1.21] & 1.05 [0.45] & 1.24 [0.74] \\
 & Deep SCM~\cite{pawlowski2020} & 2.16 [0.89] & 1.24 [0.42] & 0.86 [0.38] \\
 & \method & \textbf{0.73 [0.42]} & \textbf{0.71 [0.27]} & \textbf{0.62 [0.26]} \\
\hline
 & Gaussian OT~\cite{delara2024} & 1.50 [0.48] & 4.48 [1.39] & 2.16 [0.42] \\
 & Normative VAE~\cite{lawryaguila2022} & 1.76 [0.70] & 2.92 [0.99] & \textbf{2.03 [0.58]} \\
\smash{\raisebox{-0.5\normalbaselineskip}{\rotatebox[origin=c]{90}{\textbf{Real}}}} & MM-cVAE~\cite{weinberger2022} & 1.37 [0.52] & 4.36 [2.15] & 2.41 [0.80] \\
 & Latent shift~\cite{cohen2021} & 2.29 [1.91] & \textbf{2.43 [1.27]} & 2.36 [1.32] \\
 & Deep SCM~\cite{pawlowski2020} & 1.45 [0.40] & 4.79 [1.12] & 2.11 [0.37] \\
 & \method & \textbf{1.26 [0.80]} & 4.28 [2.07] & 2.08 [0.57] \\
\end{tabular}
\vspace{-3pt}
\end{table}
\noindent\textbf{Clinical score distributions of real-patient twins.}
\label{sec:res-real}
We evaluated real-patient twins using CranioRate severity and CMD scores~\cite{bhalodia2020,beiriger2024}. Out of all held-out patients 91\% of metopic twins and 99\% of sagittal twins are within the normal severity range and 57\% of unicoronal twins had CMD in the normal range as shown in Fig.~\ref{fig:jsd}B. The presence rule corrected 90\%, 96\%, and 95\% of metopic, sagittal, and unicoronal cases, the remaining patients are very mild and close to the normal range. In Fig.~\ref{fig:jsd}B, twins from \method and the strongest baselines overlapped more with the score distributions of normal children. In Fig.~\ref{fig:jsd}A, \method reduced the Jensen-Shannon divergence (JSD) to the normal reference across all diagnoses. For metopic and sagittal cases, their divergence was also lower than that of the postoperative reference scans. Gaussian OT~\cite{delara2024}, Deep SCM~\cite{pawlowski2020}, and MM-cVAE~\cite{weinberger2022} reached a lower divergence for all three diagnoses but altered every normal scan and had higher reconstruction errors in regions that were not affected, as reported in Tables~\ref{tab:synth} and~\ref{tab:unique}.
Figure~\ref{fig:postop}A compares twins with postoperative scans as a descriptive reference. Sagittal twins scored closer to normal children and for metopic cases, the two distributions overlapped. 

%


\noindent\textbf{Clinical interpretability and plausibility of twins.}\label{H4}
Two expert clinicians blinded to the source of each skull independently evaluated individual learned phenotype atoms and reconstructed twins. For each skull they gave a 0-4 severity rating, and for atoms and deformities they named the affected suture. The clinicians agreed more on atoms than on twins (weighted $\kappa$ 0.70 vs.\ 0.39).

\noindent\textit{Phenotype atoms.}
The clinicians reviewed six atoms applied individually to a normal reference skull at activations estimated for matched held-out patients. They also reviewed the six full patient deformities, four normal-variation decoy patterns, and four normal skulls. Each clinician named the correct diagnosis for four of six atoms and called all six full deformities. Every atom called craniosynostosis was assigned the correct suture. The metopic atom with the smallest contribution, 0.9\,mm, was called normal by both clinicians.
One metopic atom showed trigonocephaly with a metopic ridge, and another showed narrow temples with biparietal widening. The clinicians described the sagittal atoms as a long, narrow skull with frontal bossing and occipital prominence. Decoys were rated normal in six of eight ratings, and each clinician rated one of four unaffected skulls, shown with a heat map to the mean normal, as normal.

\noindent\textit{Reconstructed twins.}
Each clinician reviewed 80 skulls without a reference, including 30 preoperative twins, 20 postoperative scans and their twins, and 10 twins of unaffected children. Across both clinicians, 52\% of preoperative twin ratings and 75\% of ratings for twins of unaffected children were normal. Sagittal preoperative twins were most often rated normal. Twins reconstructed from postoperative scans received 20 of 40 normal ratings, compared with 11 of 40 for the postoperative scans themselves. Clinician A answered ``not sure'' for 10 postoperative scans and 10 of their twins. The ratings suggest deformity is left after some surgeries.

\noindent\textbf{Ablations.}
Table~\ref{tab:ladder} adds each component to the one-pattern model in turn. Presence calibration increased the percentage of unaffected scans left unchanged from 46\% to 94\%, while median metopic twin error stayed at 2.92\,mm. The activation prior gave a small improvement, and adding shared and diagnosis-specific atoms gave the largest metopic reduction by 34\%. Selecting the atom count further reduced metopic error to 1.70\,mm, the largest gain among diagnoses. \method used a single atom for unicoronal, whose median twin error changed little across the ablations. Anchoring does not change accuracy but aids interpretation. With anchoring, the metopic atoms lie within 19$^\circ$ of their severity curve, versus 41$^\circ$ without, and atom levels order sagittal patients by severity, with Spearman $\rho=0.83$. 

\begin{table}
\vspace{3pt}
\centering
\caption{Ablations: median [IQR] twin error by diagnosis, and the percentage of unaffected scans left unchanged (mean $\pm$ SD across folds). Rows add components sequentially, task-based atom count gives the \method. Last row: without anchoring.}
\label{tab:ladder}
\scriptsize
\setlength{\tabcolsep}{1.8pt}
\renewcommand{\arraystretch}{0.92}
\begin{tabular}{c|c||c|c|c||c}
 & \textbf{Configuration} & \textbf{Metopic} $\downarrow$ & \textbf{Sagittal} $\downarrow$ & \textbf{Unicoronal} $\downarrow$ & \textbf{Unchanged(\%)} $\uparrow$ \\
\hline
 & One pattern, always removed & 2.92$\,$[1.01] & 2.78$\,$[1.09] & 1.73$\,$[0.74] & 46$\,\pm\,$4 \\
\smash{\rotatebox[origin=c]{90}{\tiny\textbf{Linear}}} & + presence calibration & 2.92$\,$[1.01] & 2.78$\,$[1.09] & 1.73$\,$[0.74] & 94$\,\pm\,$4 \\
 & + activation prior & 2.85$\,$[1.03] & 2.76$\,$[1.07] & 1.72$\,$[0.76] & 94$\,\pm\,$4 \\
\hline
 & + shared and single atom & 1.87$\,$[0.87] & 1.95$\,$[1.00] & 1.74$\,$[0.75] & 95$\,\pm\,$4 \\
\smash{\rotatebox[origin=c]{90}{\tiny\textbf{Atoms}}} & + task-based count (\method) & \textbf{1.70$\,$[0.95]} & \textbf{1.91$\,$[0.98]} & 1.75$\,$[0.76] & 95$\,\pm\,$4 \\
 & \quad without severity anchoring & 1.70$\,$[0.95] & 1.90$\,$[0.96] & 1.74$\,$[0.75] & 94$\,\pm\,$4 \\
\end{tabular}
\vspace{-3pt}
\end{table}
\noindent\textbf{Reconstruction uncertainty.}
\method samples 1,000 plausible twins per patient. The RMS displacements from the input scan define a nominal 90\% interval for the amount of correction, adjusted by conformalized quantile regression~\cite{romano2019}. On held-out synthetic cases with $k=10$ donors, calibration increased coverage of the true displacement from 73--78\% to 88--93\% across diagnoses. Intervals calibrated at $k=10$ covered 69--78\% of cases, and calibrating at $k=1$ gave 87--92\% coverage with wider intervals. On synthetic patients, pointwise variation follows the twin error with Spearman $\rho$ of 0.55, 0.53, and 0.51 for metopic, sagittal, and unicoronal cases, with one example per diagnosis in Fig.~\ref{fig:qual}B. On real scans, we grouped twins into three residual CMD bands with cutoffs of 22 and 30. In Fig.~\ref{fig:postop}B, median uncertainty $U$ increased across the bands in all three diagnoses, metopic 1.27 to 1.44\,mm, sagittal 1.23 to 1.41\,mm, unicoronal 0.95 to 1.42\,mm. Over all 659 metopic, 671 sagittal, and 350 unicoronal corrected patients, Spearman $\rho$ between CMD and $U$ was 0.15, 0.17, and 0.33, all $p<0.001$.

%% file: sections/discussion.tex
\section{Conclusion}
\label{sec:conclusion}

\method reconstructs a patient's unaffected anatomy by separating individual baseline shape from sparse, severity-anchored changes, while preserving normal scans at a calibrated rate and quantifying uncertainty. Across craniosynostosis subtypes, it recovers realistic patient-specific twins, though unicoronal cases remain more challenging due to asymmetric subject-specific shape variations. Future work will extend \method to syndromic craniosynostosis and to longitudinal scans, comparing predicted twins with observed growth over time. Limitations: (i) twins are linear in the atoms; (ii) true twins exist only for synthetic patients; (iii) the presence rule leaves the mildest 4--10\% of patients uncorrected; and (iv) unicoronal twins are evaluated with CMD, which is not specific to unicoronal synostosis. Beyond craniosynostosis, the same formulation can be adapted to other conditions and organs where pathology overlaps normal variation and normative cohorts with clinical severity ratings exist.


\newpage